\documentclass[letterpaper]{article} %
\usepackage{aaai2027}  %
\usepackage{times}  %
\usepackage{helvet}  %
\usepackage{courier}  %
\usepackage[hyphens]{url}  %
\usepackage{graphicx} %
\usepackage{natbib}  %
\usepackage{caption} %
\usepackage{algorithm}
\usepackage{newfloat}
\usepackage{listings}
\DeclareCaptionStyle{ruled}{labelfont=normalfont,labelsep=colon,strut=off} %
\floatstyle{ruled}
\newfloat{listing}{tb}{lst}{}
\floatname{listing}{Listing}
\usepackage{amsmath}
\usepackage{xspace}

\usepackage{amssymb}
\usepackage{algpseudocode}
\usepackage{multirow}
\usepackage{colortbl}
\usepackage{booktabs}
\definecolor{darkgreen}{RGB}{0, 100, 0}
\definecolor{lightgreenzh}{RGB}{0,150,0}
\usepackage{siunitx}
\usepackage{makecell}
\usepackage{tcolorbox}
\tcbuselibrary{listings,breakable}
\newtcolorbox{promptbox}[1]{colback=white, colframe=gray!50!black, title=#1, breakable, before=\par}

\usepackage{enumitem}

\newcommand{\method}{MemForage\xspace}

\makeatletter
\renewcommand{\@fnsymbol}[1]{%
    \ifcase#1\or
        \textsection\or
        \ensuremath{\dagger}\or
        \ensuremath{\ast}\or
        \ensuremath{\ddagger}\or
        \textparagraph\or
        \ensuremath{\Vert}%
    \else\@ctrerr\fi
}
\makeatother

\title{\method: Learning to Forage in Structured Memory via Reinforcement Learning}
\author{
    Naen Xu\textsuperscript{1,2},
    Wanqing Cui\textsuperscript{2}\thanks{Research mentor.},
    Yibo Hu\textsuperscript{2}\thanks{Project leader.},
    Shixin Hong\textsuperscript{2},
    Hengyu An\textsuperscript{1},\\
    Meiguang Jin\textsuperscript{2},
    Junfeng Ma\textsuperscript{2},
    Chunyi Zhou\textsuperscript{1},
    Yuyuan Li\textsuperscript{3},
    Tianyu Du\textsuperscript{1}\thanks{Corresponding author.}
}
\affiliations{
    \textsuperscript{1}Zhejiang University\\
    \textsuperscript{2}Taobao \& Tmall Group of Alibaba\\
    \textsuperscript{3}Hangzhou Dianzi University\\
    \{xunaen, anhengyu, zhouchunyi, zjradty\}@zju.edu.cn\\
    \{cuiwanqing.cwq, boxuan.hyb, hongshixin.hsx, meiguang.jmg, jack.majf\}@taobao.com\\
    y2li@hdu.edu.cn
}

\usepackage{bibentry}

\begin{document}

\maketitle

\begin{abstract}
Question answering over long-horizon dialogues is inherently challenging, as it demands tracking information accumulated across thousands of conversational turns. External memory architectures have emerged as the predominant approach to augmenting LLMs, yet they face critical limitations: compression-based memory discards retrieval-critical context, fixed single-turn access policies cannot adapt to question complexity, and sparse terminal rewards provide no per-step feedback to distinguish productive retrieval actions from redundant ones. We observe that the fundamental abstraction for long-horizon memory utilization is not a fixed retrieval workflow driven by LLMs, but an adaptive exploration process in which an autonomous agent iteratively queries memory and decides when gathered evidence is sufficient. We propose \method, an end-to-end agent for long-horizon dialogue QA trained through reinforcement learning to learn adaptive multi-turn foraging strategies over structured memory. \method couples a hierarchical episodic memory that preserves conversations without destructive compression, a multi-turn adaptive foraging agent whose search depth adjusts to question complexity, and a reward shaping mechanism comprising an abstention penalty, a redundancy penalty, and a consolidation bonus that provides fine-grained credit assignment. Our 7B-parameter \method achieves state-of-the-art performance on the LoCoMo benchmark, improving 4.84 F1 and 2.76 accuracy points over the strongest baseline, with the learned strategies transferring zero-shot to LongMemEval. Our work establishes a new paradigm for adaptive memory utilization in long-horizon dialogues.
\end{abstract}

\section{Introduction}
\label{sec:introduction}

While Large Language Models (LLMs) demonstrate remarkable capabilities across a wide range of tasks~\citep{deepseekr1,yang2024qwen2}, they exhibit limitations when engaged in 
\begin{figure}[H]
    \centering
    \includegraphics[width=\linewidth]{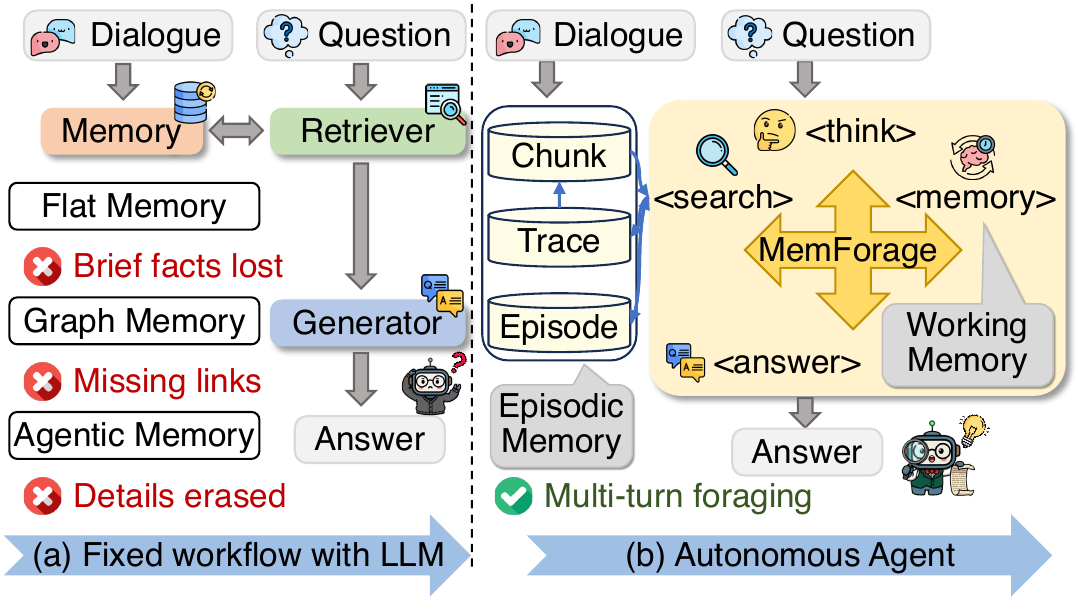}
    \caption{Paradigm shift in memory systems. (a) \textbf{Existing approaches} rely on fixed workflows and produce wrong results. (b) \textbf{\method} is an autonomous end-to-end agent trained for adaptive reasoning.}
    \label{fig:teaser}
\end{figure}
\noindent long-horizon dialogue scenarios~\citep{xu2026when,xu2026statetree,xu2026fraudshield}, where conversations may span thousands of turns and users query information across sessions~\citep{maharana2024evaluating,wu2026spotlight,wu2026perceive,wu2026tsembed}. Due to fixed context windows of LLMs and the tendency to lose track of distant information~\citep{liu2024lost}, external memory architectures have emerged as the predominant approach to augment LLMs~\citep{shen2026anchormem}.

Recent memory-augmented approaches have leveraged LLMs to manage long-term conversations~\citep{zhong2024memorybank,maharana2024evaluating,xu2025amemagenticmemoryllm,wu2026dont,wu2026memory}. As illustrated in Figure~\ref{fig:teaser}(a), these approaches design fixed workflows comprising multiple carefully crafted components, including flat key-value stores~\citep{zhong2024memorybank}, graph-structured memory~\citep{kang2025memory}, and agentic memory pipelines~\citep{memoryr1_2025}. While achieving promising results, they present several critical limitations that collectively impair their ability to solve questions: %
(i) \textbf{Destructive construction.} These systems compress conversations through incremental summarization, inevitably discarding contextual nuances and retrieval-critical details, making it impossible to recover fine-grained evidence when needed~\cite{chhikara2025mem0}.
(ii) \textbf{Fixed retrieval paradigm.} Such manually designed fixed retrieval strategies constrain the model's divergent thinking, 
\begin{figure*}[t]
    \centering
    \includegraphics[width=\linewidth]{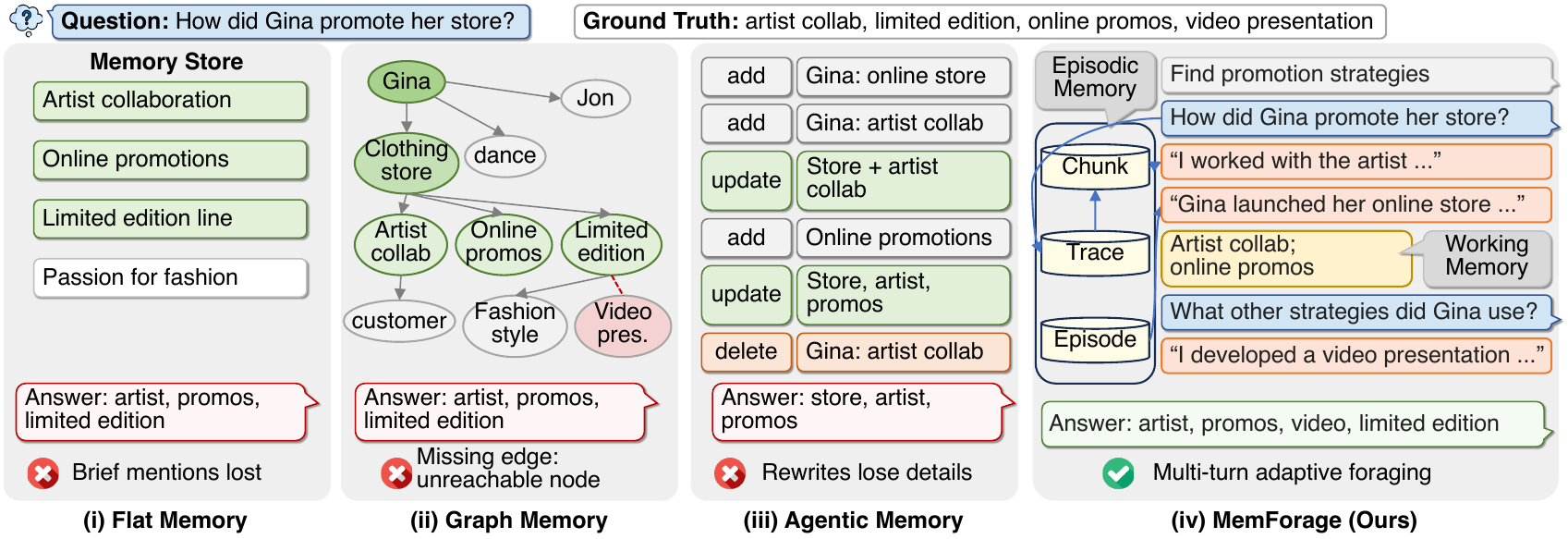}
    \caption{Comparison of \textbf{fixed workflow memory utilization} (i/ii/iii) and \textbf{\method's multi-turn adaptive foraging} (iv). Our agent queries the hierarchical episodic memory iteratively, consolidates evidence into working memory, and adjusts search depth based on question complexity.} %
    \label{fig:framework}
\end{figure*}
as they apply a single-turn access policy regardless of question complexity, unable to adaptively adjust search depth for multi-hop queries that require sequential, iterative evidence gathering~\cite{trivedi2023interleaving,jiang2023active}.
(iii) \textbf{Sparse credit assignment.} Even RL-based approaches such as Memory-R1~\citep{memoryr1_2025} still adopt a single-turn retrieval strategy with only terminal reward, providing no per-step feedback and making the agent unable to distinguish productive retrieval actions from redundant ones.

To address these limitations, inspired by the recent emergence of OpenAI o1~\citep{jaech2024openai} and DeepSeek-R1~\citep{deepseekr1}, along with growing research on RL-trained search agents~\citep{jin2025search}, we present \method, an end-to-end agent trained with Group Relative Policy Optimization (GRPO)~\citep{shao2024deepseekmath} for adaptive multi-turn memory utilization.
The key insight is that \textbf{the fundamental abstraction for long-horizon memory utilization is not a fixed retrieval workflow driven by LLMs, but an adaptive exploration process} in which an autonomous agent iteratively queries memory, consolidates findings, and decides when the gathered evidence is sufficient.

As illustrated in Figures~\ref{fig:teaser}(b) and~\ref{fig:framework}, \method replaces fixed retrieval workflows with an autonomous agent trained for adaptive reasoning through three designs: 
(i) To overcome destructive construction, we introduce a hierarchical episodic memory that organizes conversations into chunks, traces, and episodes, preserving original content while enabling multi-granularity retrieval. 
(ii) To break the fixed retrieval paradigm, we define an expanded action space (\texttt{<search>}, \texttt{<memory>}, \texttt{<answer>}) that enables the agent to autonomously develop question-specific strategies through reinforcement learning, naturally adjusting search depth to question complexity.
(iii) To resolve sparse credit assignment, we design a multi-component reward shaping mechanism comprising an abstention penalty, a redundancy penalty, and a consolidation bonus that evaluates each search by whether it surfaces new evidence, penalizing redundant queries. Thus, the agent learns to continue searching when queries yield new evidence and to stop when retrieval returns diminish. %

Experimental results demonstrate that our 7B-parameter and 8B-parameter \method variants achieve state-of-the-art performance on LoCoMo~\cite{maharana2024evaluating}. Trained on LoCoMo with contexts of 10K tokens, \method generalizes to long-term conversation reasoning on much longer 128K benchmarks LongMemEval~\cite{wu2024longmemeval}.

Our contributions are summarized as follows.
\begin{itemize}[nosep, leftmargin=11pt]
    \item We propose MemForage, a hierarchical episodic memory system that organizes long conversations into three linked retrieval levels (chunks, traces, and episodes), preserving the original content without destructive compression. %

    \item We propose an end-to-end autonomous agent trained with GRPO over a structured action space, replacing fixed retrieval pipelines with RL-learned adaptive strategies that automatically adjust search depth to question difficulty.

    \item We introduce a reward shaping mechanism comprising an abstention penalty, a redundancy penalty, and a consolidation bonus that provides fine-grained credit assignment beyond the terminal reward, enabling the agent to learn efficient foraging strategies under sparse terminal rewards.

    \item Extensive experiments on LoCoMo and LongMemEval demonstrate that \method achieves state-of-the-art results compared to existing memory architectures.
\end{itemize}

\section{Related Work}
\label{sec:related_work}

\paragraph{Memory-augmented LLM systems.}
Augmenting LLMs with external memory is a strategy for overcoming context-window limitations~\citep{zhong2024memorybank}.
A-Mem~\citep{xu2025amemagenticmemoryllm} dynamically creates and links structured notes across sessions. Mem0~\citep{chhikara2025mem0} supports modular in-context memory operations for scalable deployment. MemoryOS~\citep{kang2025memory} treats memory as a system-level abstraction with unified read/write interfaces. LightMem~\citep{fang2025lightmem} reduces construction cost through lightweight encoding and selective summarization. 
Despite these advances in memory construction, the utilization phase (deciding when to retrieve, when to consolidate, and when to answer) remains fixed pipelines.
\method treats utilization itself as a learned decision problem, where an agent dynamically forages over a hierarchical memory index and decides when the gathered evidence is sufficient.

\paragraph{Reinforcement learning for memory access.}
Applying RL to memory utilization enables the learning of adaptive retrieval strategies.
Memory-R1~\citep{memoryr1_2025} trains a Memory Manager that performs structured operations (add, update, delete) and an Answer Agent for single-turn responses.
However, its utilization remains single-turn: the agent does not issue follow-up queries or track cumulative information gain across searches.
Search-R1~\citep{jin2025search} applies RL to search from Wikipedia, demonstrating that multi-turn retrieval can improve answer quality.
However, such systems~\cite{gong2026temp} operate over unbounded open search engines where the evidence space is large and noisy, which is not suitable for handling long-horizon dialogues.
\method targets a pre-built hierarchical memory with a finite retrieval space by an end-to-end autonomous agent.

\begin{figure*}[t]
    \centering
    \includegraphics[width=\linewidth]{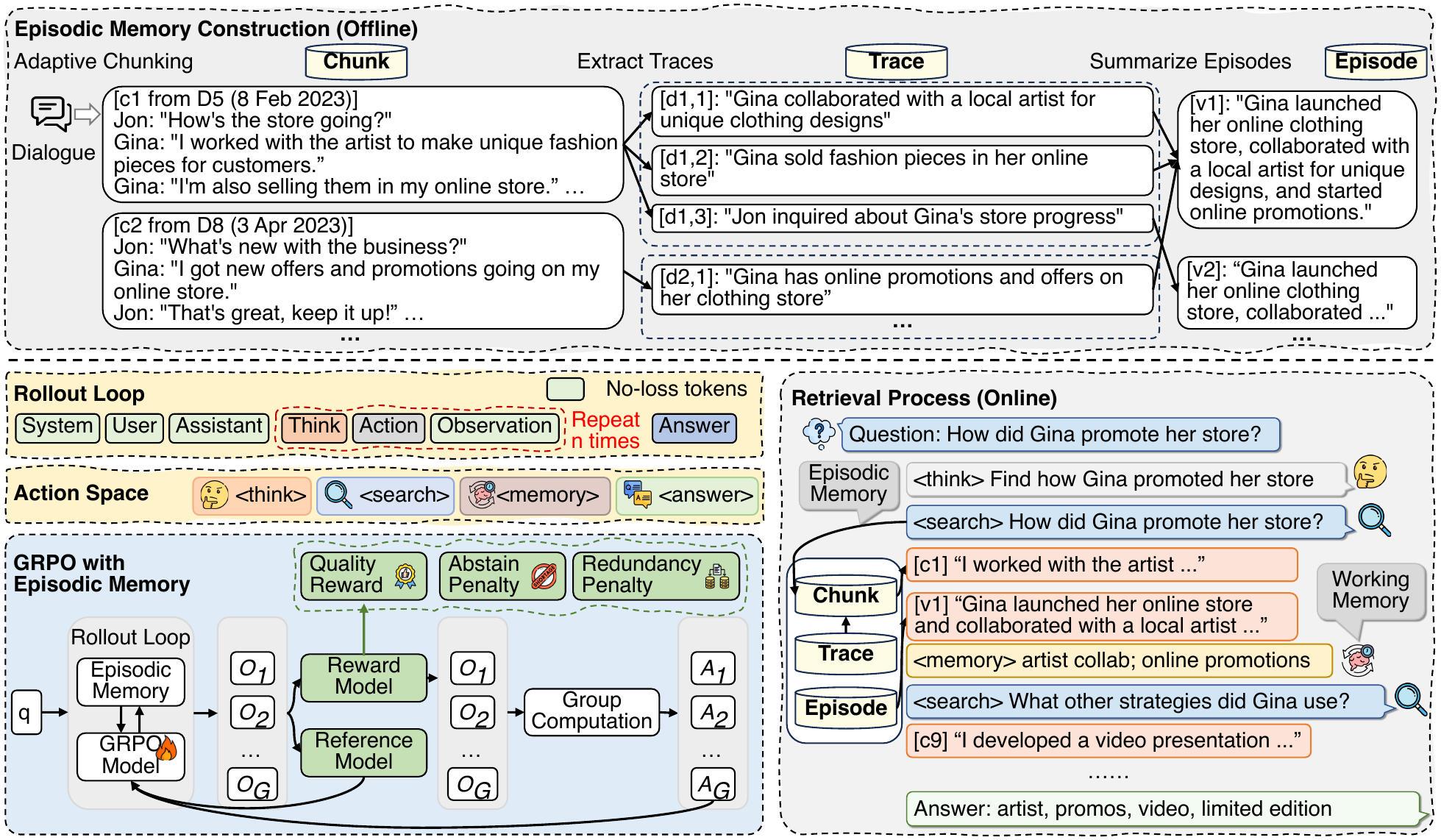}
    \caption{Overview of \method. The hierarchical episodic memory organizes conversations into chunks, traces, and episodes (up). The agent accesses this memory through a structured action space and is trained with GRPO under reward shaping (down).}
    \label{fig:method}
\end{figure*}

\section{Methodology}
\label{sec:methods}

\subsection{Overview}
\label{sec:method_overview}

In this section, we present \method, a framework that couples structured episodic memory construction with RL-trained multi-turn memory utilization. %
As illustrated in Figure~\ref{fig:framework}, the methodology comprises three components: (1) a \textbf{hierarchical episodic memory} with three levels of abstraction; %
(2) an \textbf{episodic memory access agent} with a structured action space; %
and (3) a \textbf{GRPO training procedure with multi-component reward shaping}. %

\subsection{Problem Formulation}
\label{sec:formulation}

Given a conversation $\mathcal{C} = \{u_1, \ldots, u_N\}$ and a question $q$, we preprocess $\mathcal{C}$ into an episodic memory $\mathcal{M}$ and frame the answering process as an MDP defined by $(\mathcal{S}, \mathcal{A}, \mathcal{P}, \mathcal{R})$.
The state space $\mathcal{S}$ consists of states $s_t = (q, h_t)$, where $h_t = [a_0, o_1, a_1, o_2, \ldots, a_{t-1}, o_t]$ is the interaction history of actions $a_i$ and observations $o_i$.
The action space $\mathcal{A} = \{\texttt{<think>}, \texttt{<search>}, \texttt{<memory>}, \texttt{<answer>}\}$.
The transition function $\mathcal{P}(s_{t+1} \mid s_t, a_t)$ operates as follows: when $a_t = \texttt{<search>}$, the environment returns retrieved evidence $o_{t+1} = \text{Retrieve}(a_t, \mathcal{M})$; when $a_t \in \{\texttt{<think>}, \texttt{<memory>}\}$, no external observation is generated ($o_{t+1} = \varnothing$); and when $a_t = \texttt{<answer>}$, the episode terminates.
$\mathcal{R}$ is the reward function.

\subsection{Episodic Memory Construction}
\label{sec:memory_construction}

\paragraph{Motivation.}
To preserve the original conversational content while enabling efficient retrieval, we construct a hierarchical episodic memory $\mathcal{M} = (\mathcal{M}_{\text{chunk}}, \mathcal{M}_{\text{trace}}, \mathcal{M}_{\text{episode}})$ organized at three complementary levels of abstraction.

\paragraph{Conversation chunks ($\mathcal{M}_{\text{chunk}}$).}
We segment the conversation using a target token budget $B$. Utterances are accumulated until exceeding $B$, at which point a new chunk begins. To maintain local coherence at boundaries, the last utterance of $c_{i-1}$ is duplicated as the first utterance of $c_i$. Each chunk $c_i$ retains the original conversational context and is embedded with a sentence-transformer model $\phi$:
\begin{equation}
    \mathbf{e}_i^{\text{chunk}} = \phi(c_i), \quad c_i \in \mathcal{M}_{\text{chunk}}.
\end{equation}

\paragraph{Extracted traces ($\mathcal{M}_{\text{trace}}$).}
From each chunk $c_i$, an LLM extracts traces, i.e., concise factual statements capturing key entities, relations, and assertions. Each trace $d_{i,j}$ is embedded and linked to its source chunk:
\begin{equation}
    \mathbf{e}_{i,j}^{\text{trace}} = \phi(d_{i,j}), \quad \text{link}(d_{i,j}) = c_i.
\end{equation}
These links enable a two-stage access strategy: first identify relevant traces through lightweight embedding similarity, then ground them in the full conversational context of the source chunk.

\paragraph{Summarized episodes ($\mathcal{M}_{\text{episode}}$).}
Episodes provide a coarser abstraction by grouping semantically related traces across different chunks and summarizing them into compact narrative statements. Construction proceeds in two steps.

\textit{Trace grouping.}\;
For each trace $d_{i,j}$, we retrieve the top-$M$ most similar traces from chunks other than $c_i$, retaining only those with cosine similarity above a threshold $\rho$. This yields a trace group $\mathcal{G}_{i,j} = \{d_{i,j}\} \cup \{d_{i',j'}\}$ containing the anchor trace plus at most $M$ supporting traces, each from a distinct chunk. To avoid redundant episodes, we deduplicate groups whose anchor traces have mutual similarity exceeding $\rho$, keeping only the group with higher similarity.

\textit{Episode synthesis.}\;
An LLM synthesizes each retained group $\mathcal{G}_{i,j}$ and its source chunks into an episode summary $v_k$, a higher-level narrative of the activity or state change shared by the traces. The resulting episodes are embedded:
\begin{equation}
    \mathbf{e}_k^{\text{episode}} = \phi(v_k), \quad v_k \in \mathcal{M}_{\text{episode}}.
\end{equation}

All embeddings are stored in a vector database. This three-level design preserves original content at the chunk level while offering progressively more abstract retrieval targets.

\paragraph{Retrieval strategy.}
Given a query $q$ with embedding $\mathbf{e}_q = \phi(q)$, retrieval proceeds as follows:
(i) retrieve the top-$K$ traces by $\cos(\mathbf{e}_q, \mathbf{e}_{i,j}^{\text{trace}})$ and return their linked source chunks via $\text{link}(d_{i,j}) = c_i$;
(ii) independently retrieve the top-$K$ episodes by $\cos(\mathbf{e}_q, \mathbf{e}_k^{\text{episode}})$.
The final retrieved set is the union of trace-linked chunks and episodes.
Queries return only unseen items, automatically excluding previous retrievals. This non-repeating mechanism yields diminishing returns across searches, encouraging the agent to change strategy or stop when no new evidence remains.

\subsection{Episodic Memory Access Agent}
\label{sec:agent_architecture}

\paragraph{Motivation.}
To enable adaptive, question-dependent memory access, we design the \method agent with a structured action space that decomposes memory utilization into internal reasoning and external access:
\begin{equation}
    \mathcal{A} = \mathcal{A}_{\text{internal}} \cup \mathcal{A}_{\text{external}},
\end{equation}
where $\mathcal{A}_{\text{internal}} = \{\texttt{<think>}, \texttt{<memory>}\}$ operates on the agent's working state without querying $\mathcal{M}$, and $\mathcal{A}_{\text{external}} = \{\texttt{<search>}\}$ issues queries against the episodic memory. The terminal action \texttt{<answer>} ends the episode.

Before selecting each action, the agent performs chain-of-thought reasoning~\cite{wei2022chain} within \texttt{<think>}...\texttt{</think>} to assess current evidence and plan the next step. This mandatory reasoning involves no environment interaction or additional retrieval turn.

Concretely, \texttt{<search>}$q$\texttt{</search>} retrieves from $\mathcal{M}$ via the trace-first strategy and returns results in \texttt{<information>} tags. \texttt{<memory>} stores key findings as numbered facts in working memory, while \texttt{<answer>} produces the final response. At each step, the policy samples $a_t \sim \pi_\theta(a_t \mid s_t)$ and receives observation $o_{t+1}$. For \texttt{<search>}, generation halts at \texttt{</search>} to let the environment process the query, and retrieved results $o_{t+1} = \text{Retrieve}(a_t, \mathcal{M})$ are appended to the context for the next step. For \texttt{<memory>} and \texttt{<answer>}, generation proceeds without interruption, enabling memory consolidation and final answer generation in a single decoding pass.

\paragraph{Working Memory Consolidation.}
Raw retrieval results alone are insufficient for multi-hop questions. The agent uses \texttt{<memory>} to consolidate relevant findings into facts. This creates a two-tier architecture: episodic memory provides broad evidence via retrieval, and working memory holds a compressed, task-specific representation. Since \texttt{<memory>} does not trigger an environment response, it shares the same decoding pass as \texttt{<answer>}. This adds reasoning depth without extra interaction turns.
The structured action space has three advantages:
(i) it separates evidence acquisition from synthesis;
(ii) it makes trajectory length adaptive to question difficulty;
(iii) it exposes intermediate signals (e.g., information gain) that can be shaped by RL.

\subsection{Training with Reinforcement Learning}
\label{sec:rl_training}

\paragraph{Training Algorithm.}
We train the \method agent with Group Relative Policy Optimization (GRPO)~\citep{shao2024deepseekmath}, which computes advantages by comparing returns within a group of $G$ trajectories sampled from the same prompt. For each training step, we sample a batch of questions and generate $G$ trajectories per question with the current policy. Each trajectory is unfolded as a multi-turn interaction until \texttt{<answer>} is issued or the turn limit is reached. The policy is then updated based on the group-relative advantages. Following \citet{jin2025search}, loss masking is applied to retrieved tokens: the policy gradient and KL divergence are computed only over agent-generated tokens, while retrieval results injected by the environment are excluded, to focus optimization on query and utilization strategies.

\paragraph{Reward Design.}
We design the trajectory-level reward to provide credit assignment for intermediate retrieval steps. The overall reward decomposes into an answer-quality term and two auxiliary shaping penalties:
\begin{equation}
    R = R_{\text{Ans}} \;-\; \lambda_1 \cdot \mathbb{I}[n_s = 0] \;-\; \lambda_2 \cdot \textstyle\sum_{t=1}^{n_s} \mathbb{I}[\Delta_t = \emptyset],
\end{equation}
where $n_s$ is the total number of \texttt{<search>} actions in the trajectory. The three components are:

\noindent\textbf{(1) Answer Quality Reward} ($R_{\text{Ans}}$).\;
The primary reward $R_{\text{Ans}}$ integrates token-level F1 with a consolidation bonus for evidence consolidation:
\begin{equation}
    R_{\text{Ans}} = \begin{cases}
    R_{\text{F1}}, & \text{if } R_{\text{F1}} > 0, \\
    \lambda_3, & \text{if } R_{\text{F1}} = 0 \text{ and } \mathcal{R}_{\text{Mem}} = 1, \\
    0, & \text{otherwise},
    \end{cases}
\end{equation}
where $R_{\text{F1}}$ is the F1 between the generated and ground-truth answers, and $\mathcal{R}_{\text{Mem}} = \mathbb{I}[\text{tokens}(a) \subseteq \text{tokens}(o_{\text{mem}})]$ indicates whether the concatenated \texttt{<memory>} outputs contain the answer tokens. When the final answer is incorrect ($R_{\text{F1}} = 0$) but the agent has consolidated correct evidence, it still receives the consolidation bonus $\lambda_3$, providing learning signal for intermediate retrieval steps.

\noindent\textbf{(2) Abstention Penalty} ($\lambda_1$).\;
The term $\lambda_1 \cdot \mathbb{I}[n_s = 0]$ penalizes answering without a \texttt{<search>} action, preventing the policy from bypassing memory access.

\noindent\textbf{(3) Redundancy Penalty} ($\lambda_2$).\;
Following \citet{igpo2025}, we view multi-turn memory access as incremental evidence acquisition. Let $\mathcal{E}_t$ denote the cumulative set of unique results (across trace and episode levels) up to the $t$-th search, with $\mathcal{E}_0 = \emptyset$. The information gain of each search is:
\begin{equation}
    \Delta_t = \mathcal{E}_t \setminus \mathcal{E}_{t-1}.
\end{equation}
The term $\lambda_2 \cdot \mathbb{I}[\Delta_t = \emptyset]$ penalizes each search that retrieves no new evidence ($\Delta_t = \emptyset$), discouraging redundant retrieval.

\section{Experiments}
\label{sec:experiments}
\subsection{Experimental Setup}

\paragraph{Datasets.}
We evaluate \method on two long multi-session QA benchmarks: LoCoMo~\cite{maharana2024evaluating} and LongMemEval~\cite{wu2024longmemeval}. 
LoCoMo comprises 10 multi-session dialogues, averaging 600 turns and 26k tokens each. We follow the split used by Memory-R1~\citep{memoryr1_2025}, with 152 training, 81 validation, and 1{,}307 test QA pairs from 1, 1, and 8 mutually disjoint dialogues, respectively. We evaluate four question categories: Single-Hop, Multi-Hop, Open-Domain, and Temporal. For LongMemEval, we use the LongMemEval-S subset~\cite{wu2024longmemeval}, comprising 500 dialogue histories with an average of 50 sessions and 110k tokens each.

\paragraph{Baselines.}
We compare \method with the following six baselines.
(i) \textbf{RAG}~\citep{maharana2024evaluating}, a default chunk-and-retrieve pipeline.
(ii) \textbf{A-Mem}~\citep{xu2025amemagenticmemoryllm}, an agentic memory system that creates, links, and updates structured memories across sessions.
(iii) \textbf{Mem0}~\citep{chhikara2025mem0}, a modular memory system with explicit in-context memory operations.
(iv) \textbf{MemoryOS}~\citep{kang2025memory}, a system-level framework that treats memory as an operating system abstraction for LLMs with unified read/write mechanisms.
(v) \textbf{LightMem}~\citep{fang2025lightmem}, a lightweight method utilizing efficient encoding and selective summarization.
(vi) \textbf{Memory-R1}~\citep{memoryr1_2025}, a GRPO-driven RL framework optimizing memory utilization.
For LoCoMo, we run LightMem ourselves and use the results reported by Memory-R1~\citep{memoryr1_2025} for the other baselines.

\paragraph{Evaluation Metrics.}
We report three metrics: token-level F1~\cite{rajpurkar2016squad}, BLEU-1, and LLM-as-a-Judge~\cite{zheng2023judging} accuracy (ACC). F1 and BLEU-1 measure lexical overlap with ground-truth answers; an external LLM judges semantic correctness and relevance.

\paragraph{Implementation details.}
We segment conversations with a budget of 128 tokens and one-utterance overlap, use an embedding similarity threshold $\rho = 0.80$ with $M = 5$ supporting traces, and limit generation to 4{,}096 tokens per step.

\subsection{Main Results}

\paragraph{\method surpasses memory-augmented baselines.}
Table~\ref{tab:main_results} reports LoCoMo results across four question categories. \method consistently outperforms all baselines on both LLaMA-3.1-8B-Instruct and Qwen-2.5-7B-Instruct models.
\method achieves the highest overall F1 of 47.98, BLEU-1 of 40.23, and accuracy of 64.27 on Qwen-2.5-7B-Instruct.
Notably, the gains are most pronounced on Single-Hop and Multi-Hop with F1 improvements of 17.56 and 7.65, where the agent learns to issue precise trace-level queries for factual retrieval and to decompose compound questions into sequential sub-queries.
On LLaMA-3.1-8B, \method achieves 65.26 accuracy and leads across all categories.

\begin{table*}[tp]
\centering
\begingroup
\small
\setlength{\tabcolsep}{3pt}
\begin{tabular}{l|l|ccc|ccc|ccc|ccc|ccc}
\toprule
\multirow{2}{*}{\textbf{Model}} & \multirow{2}{*}{\textbf{Method}} &
\multicolumn{3}{c|}{\textbf{Single-Hop}} &
\multicolumn{3}{c|}{\textbf{Multi-Hop}} &
\multicolumn{3}{c|}{\textbf{Open-Domain}} &
\multicolumn{3}{c|}{\textbf{Temporal}} &
\multicolumn{3}{c}{\textbf{Overall}} \\
& & F1 & BLEU & ACC
& F1 & BLEU & ACC
& F1 & BLEU & ACC
& F1 & BLEU & ACC
& F1 & BLEU & ACC \\
\midrule

\multirow{7}{*}{\rotatebox{90}{%
    \begin{tabular}{c}
        \textbf{LLaMA-3.1-8B} \\
        \textbf{Instruct}
    \end{tabular}}}
& RAG   & 12.25 & 9.77 & 13.76 & 13.69 & 10.96 & 20.48 & 11.59 & 8.30 & 15.90 & 9.38 & 8.15 & 4.65 & 11.41 & 8.71 & 13.62 \\
& A-Mem          & 21.62 & 16.93 & 44.70 & 13.82 & 11.45 & 34.94 & 34.67 & 29.13 & 49.37 & 25.77 & 22.14 & 36.43 & 29.20 & 24.40 & 44.76 \\
& Mem0           & 27.29 & 18.63 & 43.88 & 18.59 & 13.86 & 37.35 & 34.03 & 24.77 & 52.30 & 26.90 & 21.06 & 31.40 & 30.41 & 22.22 & 45.68 \\
& MemoryOS            & 31.89 & 23.05 & 52.68 & 13.80 & 12.78 & 31.33 & 40.74 & 33.67 & 57.32 & 28.74 & 21.44 & 23.64 & 35.04 & 27.99 & 48.20 \\
& LightMem       & 38.78 & 33.12 & 56.26 & 25.62 & 19.65 & 42.17 & 18.37 & 16.32 & 32.22 & 36.17 & 26.64 & 38.37 & 33.81 & 27.63 & 47.44 \\
& Memory-R1 & 35.73 & 27.70 & 59.83 & 35.65 & 30.77 & 53.01 & 47.42 & 41.24 & 68.62 & 49.86 & 38.27 & 51.55 & 45.02 & 37.51 & 62.74 \\
& \cellcolor{gray!15}\textbf{\method} & \cellcolor{gray!15}\textbf{41.93} & \cellcolor{gray!15}\textbf{33.67} & \cellcolor{gray!15}\textbf{64.44} & \cellcolor{gray!15}\textbf{40.18} & \cellcolor{gray!15}\textbf{35.43} & \cellcolor{gray!15}\textbf{55.56} & \cellcolor{gray!15}\textbf{52.74} & \cellcolor{gray!15}\textbf{46.89} & \cellcolor{gray!15}\textbf{71.19} & \cellcolor{gray!15}\textbf{50.24} & \cellcolor{gray!15}\textbf{39.15} & \cellcolor{gray!15}\textbf{53.31} & \cellcolor{gray!15}\textbf{49.46} & \cellcolor{gray!15}\textbf{42.15} & \cellcolor{gray!15}\textbf{65.26} \\

\cmidrule(lr){1-17}

\multirow{7}{*}{\rotatebox{90}{%
    \begin{tabular}{c}
        \textbf{Qwen-2.5-7B} \\
        \textbf{Instruct}
    \end{tabular}}}
& RAG   & 9.57 & 7.00 & 14.99 & 11.84 & 10.02 & 19.28 & 8.67 & 6.52 & 12.97 & 8.35 & 8.74 & 5.43 & 8.97 & 7.27 & 12.17 \\
& A-Mem          & 18.96 & 12.86 & 40.72 & 14.73 & 12.66 & 31.33 & 30.58 & 26.14 & 46.86 & 23.67 & 20.67 & 28.68 & 26.08 & 21.78 & 40.78 \\
& Mem0           & 24.96 & 18.05 & 61.90 & 20.31 & 15.82 & 48.19 & 32.74 & 25.27 & 65.27 & 33.16 & 26.28 & 38.76 & 30.61 & 23.55 & 53.33 \\
& MemoryOS            & 29.55 & 22.59 & 48.14 & 21.03 & 18.41 & 38.55 & 40.85 & 36.26 & 63.18 & 26.26 & 19.70 & 24.81 & 34.64 & 29.36 & 51.26 \\
& LightMem       & 41.34 & 35.30 & 59.97 & 28.55 & 21.90 & 46.99 & 19.56 & 17.38 & 34.31 & 38.37 & 28.26 & 40.70 & 37.02 & 30.26 & 51.95 \\
& Memory-R1 & 33.64 & 26.06 & 62.31 & 23.55 & 20.71 & 40.96 & 46.86 & 40.92 & 67.78 & 47.75 & 38.49 & 49.61 & 43.14 & 36.44 & 61.51 \\
& \cellcolor{gray!15}\textbf{\method} & \cellcolor{gray!15}\textbf{51.20} & \cellcolor{gray!15}\textbf{42.85} & \cellcolor{gray!15}\textbf{69.87} & \cellcolor{gray!15}\textbf{31.20} & \cellcolor{gray!15}\textbf{22.58} & \cellcolor{gray!15}\textbf{51.85} & \cellcolor{gray!15}\textbf{48.56} & \cellcolor{gray!15}\textbf{41.73} & \cellcolor{gray!15}\textbf{69.09} & \cellcolor{gray!15}\textbf{48.63} & \cellcolor{gray!15}\textbf{39.24} & \cellcolor{gray!15}\textbf{50.37} & \cellcolor{gray!15}\textbf{47.98} & \cellcolor{gray!15}\textbf{40.23} & \cellcolor{gray!15}\textbf{64.27} \\

\bottomrule
\end{tabular}
\endgroup
\caption{Evaluation on LoCoMo across LLaMA-3.1-8B-Instruct and Qwen-2.5-7B-Instruct. We report token-level F1, BLEU-1, and LLM-as-a-Judge accuracy (ACC); the best result in each backbone group is \textbf{bold}.}
\label{tab:main_results}
\end{table*}

\begin{table*}[t]
\centering
\begingroup
\small
\setlength{\tabcolsep}{3pt}
\begin{tabular}{l|l|cccccc|c}
\toprule
\textbf{Model} & \textbf{Method} & \makecell{\textbf{Single-Session} \\ \textbf{User}}$\uparrow$ & \makecell{\textbf{Single-Session} \\ \textbf{Preference}}$\uparrow$ & \makecell{\textbf{Single-Session} \\ \textbf{Assistant}}$\uparrow$ & \makecell{\textbf{Multi-} \\ \textbf{Session}}$\uparrow$ & \makecell{\textbf{Knowledge} \\ \textbf{Update}}$\uparrow$ & \textbf{Temporal}$\uparrow$ & \textbf{Overall}$\uparrow$ \\
\midrule
\multirow{6}{*}{\makecell{\textbf{LLaMA-3.1-8B} \\ \textbf{Instruct}}}
& RAG & 40.00 & 26.67 & 10.71 & 17.29 & 25.64 & 21.05 & 22.60 \\
& A-Mem & 84.29 & 56.67 & 28.57 & 48.87 & 52.56 & 44.36 & 51.40 \\
& Mem0 & 64.29 & 46.67 & 25.00 & 42.86 & 38.46 & 33.08 & 40.80 \\
& MemoryOS & 85.71 & 60.00 & 30.36 & 50.38 & 52.56 & 44.36 & 52.40 \\
& Memory-R1 & 87.14 & 63.33 & 33.93 & 57.89 & 52.56 & 45.11 & 55.40 \\
& \cellcolor{gray!15}\method & \cellcolor{gray!15}\textbf{91.43} & \cellcolor{gray!15}\textbf{66.67} & \cellcolor{gray!15}\textbf{35.71} & \cellcolor{gray!15}\textbf{60.90} & \cellcolor{gray!15}\textbf{53.85} & \cellcolor{gray!15}\textbf{46.62} & \cellcolor{gray!15}\textbf{57.80} \\
\cmidrule(lr){1-9}
\multirow{6}{*}{\makecell{\textbf{Qwen-2.5-7B} \\ \textbf{Instruct}}}
& RAG & 25.71 & 20.00 & 21.43 & 16.54 & 32.05 & 15.04 & 20.60 \\
& A-Mem & 85.71 & 66.67 & 25.00 & 59.40 & 61.54 & 39.10 & 54.60 \\
& Mem0 & 75.71 & 53.33 & 21.43 & 51.88 & 53.85 & 33.83 & 47.40 \\
& MemoryOS & 77.14 & 53.33 & \bf 28.57 & 51.88 & 62.82 & 36.84 & 50.60 \\
& Memory-R1 & 91.40 & 66.70 & 26.80 & 63.20 & 65.40 & 41.40 & 57.80 \\
& \cellcolor{gray!15}\method & \cellcolor{gray!15}\textbf{95.71} & \cellcolor{gray!15}\textbf{70.00} & \cellcolor{gray!15}\textbf{28.57} & \cellcolor{gray!15}\textbf{66.17} & \cellcolor{gray!15}\textbf{66.67} & \cellcolor{gray!15}\textbf{42.86} & \cellcolor{gray!15}\textbf{60.20} \\
\bottomrule
\end{tabular}
\endgroup
\caption{OOD evaluation on LongMemEval. All values are LLM-as-a-Judge accuracy (ACC).}
\label{tab:longmemeval}
\end{table*}

\paragraph{\method shows robust out-of-distribution generalization.}
We evaluate \method on LongMemEval~\cite{wu2024longmemeval}.
As shown in Table~\ref{tab:longmemeval}, \method achieves 60.20 accuracy with Qwen-2.5-7B-Instruct and 57.80 accuracy with LLaMA-3.1-8B-Instruct. The method outperforms Memory-R1 by 2.40 points on both backbone models and exceeds Mem0 by 12.80 points on Qwen-2.5-7B-Instruct. The most substantial gains occur on the Single-Session User task (4.3 points) and Multi-Session (3.0 points), where adaptive retrieval delivers the strongest impact.

\subsection{Analysis}

\begin{figure*}[t]
\begin{center}
\centerline{\includegraphics[width=\linewidth]{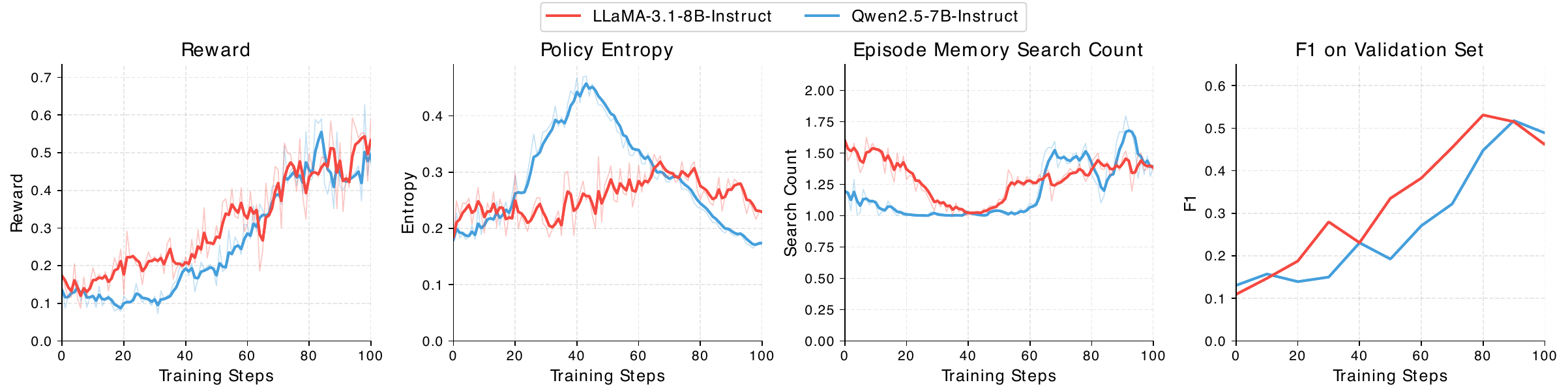}}
\caption{Training dynamics. (a) Training reward. (b) Policy entropy. (c) Average search count per question. (d) Validation F1.}
\label{fig:training}
\end{center}
\end{figure*}

\paragraph{\method learns stable and efficient foraging strategies.}
Figure~\ref{fig:training} shows three trends in \method training:
(i) The training reward and F1 score on the validation set rise together, confirming that the policy generalizes to held-out questions rather than overfitting to training signals.
(ii) Policy entropy first increases and then decreases, peaking around step~40 for Qwen and step~70 for LLaMA, as the agent transitions from broad exploration to focused exploitation.
(iii) Average search count follows a U-shaped trajectory, initially falling to 1.0 per question around step~40 as the agent issues a minimal search to evade the abstention penalty.
With further training, the agent abandons this shortcut: searches rebound and stabilize at 1.41 per question, indicating targeted, non-redundant foraging and accuracy gains from more effective retrieval rather than more queries.

\begin{figure}[t]
    \centering
    \includegraphics[width=\linewidth]{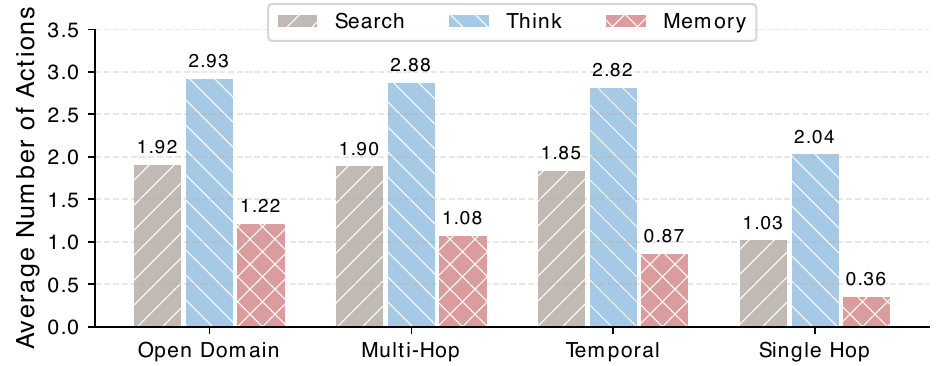}
    \caption{Average number of \texttt{<search>}, \texttt{<think>}, and \texttt{<memory>} actions per question category for Qwen-2.5-7B-Instruct on LoCoMo.}
    \label{fig:action_counts}
\end{figure}

\paragraph{The reasoning action count scales with task difficulty.}
Figure~\ref{fig:action_counts} quantifies how the trained \method agent distributes its actions.
Open-Domain, Multi-Hop, and Temporal questions use 1.85--1.92 \texttt{<search>} actions, roughly twice the 1.03 for Single-Hop. Consolidation (\texttt{<memory>}) actions increase more than three-fold, from 0.36 for Single-Hop to 0.87--1.22 for complex categories.
Even internal reasoning (\texttt{<think>}) escalates with complexity, indicating that harder questions require longer inference chains.
This pattern confirms that complex questions need richer evidence gathering, while Single-Hop questions are harmed by excessive search.
This action space lets the policy adapt search counts and consolidation timing instead of using fixed retrieval rounds.

\begin{table}[tp]
\centering
\begingroup
\small
\setlength{\tabcolsep}{1pt}
\begin{tabular*}{\columnwidth}{@{\extracolsep{\fill}}l|c|cc|c|c@{}}
\toprule
\textbf{Method} & \textbf{ACC}$\uparrow$ & \makecell{\textbf{Extract.} \textbf{(k)}$\downarrow$} & \makecell{\textbf{Summ.} \textbf{(k)}$\downarrow$} & \makecell{\textbf{Total} \textbf{(k)}$\downarrow$} & \textbf{Calls}$\downarrow$ \\
\midrule
RAG & 12.17 & 4{,}880.35 & 4{,}673.47 & 9{,}553.83 & 12{,}760 \\
A-Mem & 40.78 & 2{,}048.29 & 12{,}527.00 & 14{,}575.30 & 11{,}763 \\
Mem0 & 53.33 & 5{,}902.29 & 8{,}542.92 & 14{,}445.20 & 10{,}147 \\
MemoryOS & 51.26 & 1{,}762.96 & 2{,}462.42 & 4{,}225.38 & 14{,}318 \\
LightMem & 51.95 & \textbf{951.12} & \textbf{178.50} & \textbf{1{,}129.62} & \textbf{538} \\
\cellcolor{gray!15}\method & \cellcolor{gray!15}\textbf{64.27} & \cellcolor{gray!15}2{,}347.64 & \cellcolor{gray!15}1{,}496.78 & \cellcolor{gray!15}3{,}844.41 & \cellcolor{gray!15}3{,}647 \\
\bottomrule
\end{tabular*}
\endgroup
\caption{Memory construction cost and overall accuracy on LoCoMo. Token counts are in thousands (k).}
\label{tab:construction_cost}
\end{table}

\paragraph{\method achieves high accuracy with low cost.}
Table~\ref{tab:construction_cost} compares construction cost and accuracy. \method uses 3{,}844k tokens and 3{,}647 LLM calls, requiring 2.5$\times$ to 3.8$\times$ fewer tokens than RAG, Mem0, and A-Mem. Only LightMem is more token-efficient (1{,}130k), but at substantially lower accuracy. \method thus achieves the highest accuracy at comparatively low construction cost.

\subsection{Ablation Studies}

\begin{table}[tp]
\centering
\resizebox{\linewidth}{!}{
\setlength{\tabcolsep}{3pt}
\begin{tabular}{l|cccc}
\toprule
\textbf{Variant} & \textbf{F1}$\uparrow$ & \textbf{BLEU}$\uparrow$ & \textbf{ACC}$\uparrow$ & \makecell{\textbf{Search} \\ \textbf{Count}}$\downarrow$ \\
\midrule
\cellcolor{gray!15}\method (Full) & \cellcolor{gray!15}\textbf{47.98}\phantom{\scriptsize{-0.00}} & \cellcolor{gray!15}\textbf{40.23}\phantom{\scriptsize{-0.00}} & \cellcolor{gray!15}\textbf{64.27}\phantom{\scriptsize{-0.00}} & \cellcolor{gray!15}\textbf{1.41}\phantom{\scriptsize{-0.00}} \\
\midrule
\multicolumn{5}{l}{\textit{Architecture ablation}} \\
\quad w/o Trace Level & 34.76\textcolor{red}{\scriptsize{-13.22}} & 26.41\textcolor{red}{\scriptsize{-13.82}} & 52.03\textcolor{red}{\scriptsize{-12.24}} & 1.70\textcolor{lightgreenzh}{\scriptsize{+0.29}} \\
\quad w/o Episode Level & 36.23\textcolor{red}{\scriptsize{-11.75}} & 27.85\textcolor{red}{\scriptsize{-12.38}} & 53.56\textcolor{red}{\scriptsize{-10.71}} & 1.85\textcolor{lightgreenzh}{\scriptsize{+0.44}} \\
\quad w/o Working Memory & 41.92\textcolor{red}{\scriptsize{-6.06}} & 33.14\textcolor{red}{\scriptsize{-7.09}} & 59.68\textcolor{red}{\scriptsize{-4.59}} & 1.45\textcolor{lightgreenzh}{\scriptsize{+0.04}} \\
\quad w/o Deduplication & 44.51\textcolor{red}{\scriptsize{-3.47}} & 35.42\textcolor{red}{\scriptsize{-4.81}} & 61.82\textcolor{red}{\scriptsize{-2.45}} & 1.60\textcolor{lightgreenzh}{\scriptsize{+0.19}} \\
\midrule
\multicolumn{5}{l}{\textit{Reward ablation}} \\
\quad w/o Abstention Penalty & 13.54\textcolor{red}{\scriptsize{-34.44}} & 10.67\textcolor{red}{\scriptsize{-29.56}} & 18.13\textcolor{red}{\scriptsize{-46.14}} & 0.23\textcolor{red}{\scriptsize{-1.18}} \\
\quad w/o Redundancy Penalty & 44.83\textcolor{red}{\scriptsize{-3.15}} & 35.61\textcolor{red}{\scriptsize{-4.62}} & 62.13\textcolor{red}{\scriptsize{-2.14}} & 5.00\textcolor{lightgreenzh}{\scriptsize{+3.59}} \\
\quad w/o Consolidation Bonus & 46.31\textcolor{red}{\scriptsize{-1.67}} & 38.85\textcolor{red}{\scriptsize{-1.38}} & 62.59\textcolor{red}{\scriptsize{-1.68}} & 1.72\textcolor{lightgreenzh}{\scriptsize{+0.31}} \\
\bottomrule
\end{tabular}}
\caption{LoCoMo ablations with Qwen-2.5-7B-Instruct. Search Count: mean \texttt{<search>} actions per question.}
\label{tab:ablation}
\end{table}

\paragraph{Memory architecture ablation.}
Table~\ref{tab:ablation} shows that removing trace and episode levels reduces accuracy by 12.24 and 10.71 points and raises search counts to 1.70 and 1.85, respectively, suggesting complementary roles for fine-grained and cross-chunk retrieval. 
Without working memory, accuracy falls from 64.27 to 59.68 while searches change little (1.41 to 1.45), indicating the value of evidence consolidation. 
Removing deduplication reduces accuracy by 2.45 points and increases searches to 1.60, suggesting that filtering previously seen evidence helps avoid repeated retrieval.

\paragraph{Reward function ablation.}
In Table~\ref{tab:ablation}, removing the abstention penalty reduces accuracy by 46.14 points and search count to 0.23, highlighting the need for memory access. Removing the redundancy penalty increases searches from 1.41 to 5.00 with a 2.14-point accuracy drop, indicating its role in retrieval efficiency. Removing the consolidation bonus lowers accuracy by 1.68 points, supporting the value of consolidation feedback for effective use of retrieved evidence.

\begin{figure}[tp]
\centering
\includegraphics[width=\linewidth]{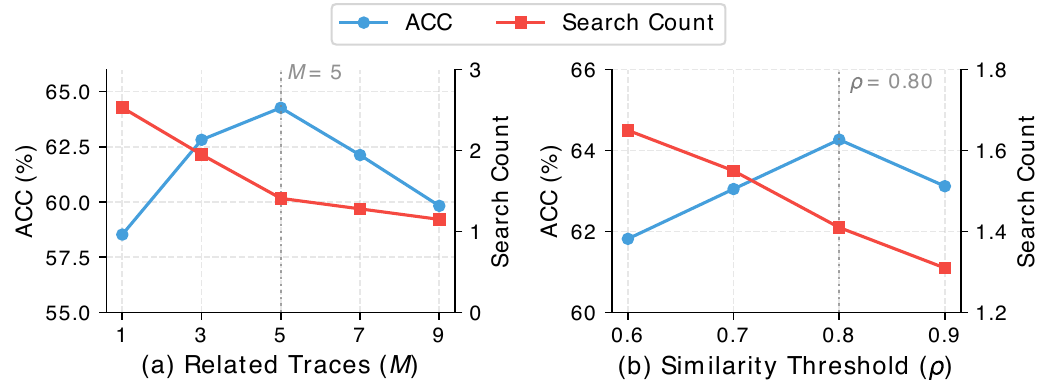}
\caption{Impact of construction hyperparameters on LoCoMo with Qwen-2.5-7B-Instruct. (a) Number of supporting traces $M$. (b) Similarity threshold $\rho$.}
\label{fig:ablation_granularity_rho}
\end{figure}

\paragraph{Episode granularity shapes the trade-off between precision and coverage.}
Figure~\ref{fig:ablation_granularity_rho}(a) reports accuracy as we vary the limit $M$ on supporting traces per episode.
With $M=1$, each episode contains at most two traces, so the summaries are too fine-grained to bridge evidence across distant chunks; accuracy is only 58.53 and the agent issues 2.53 searches per question.
Raising $M$ to 5 yields at most six traces per episode and produces the best results, with accuracy of 64.27 and search count of 1.41.
At $M=9$, episodes become overly broad: searches fall to 1.15, but accuracy drops to 59.83 because coarse summaries dilute answer-critical details.

\paragraph{Similarity threshold $\rho$ balances episode quality and coverage.}
Figure~\ref{fig:ablation_granularity_rho}(b) varies $\rho$, the minimum cosine similarity for grouping traces into episodes.
With $\rho=0.80$, the system achieves the best overall accuracy of 64.27; lowering to $\rho=0.60$ admits excessively noisy trace groups that degrade overall precision by 3.13 F1 points, while raising to $\rho=0.90$ discards valid cross-chunk connections, dropping Multi-Hop accuracy from 51.85 to 46.99 and overall accuracy to 63.12.
Search count decreases monotonically with $\rho$ from 1.65 to 1.31, as fewer episodes mean the agent exhausts available evidence faster.
The sweet spot at $\rho=0.80$ provides sufficient cross-chunk episodes for complex queries without introducing spurious associations.

\section{Conclusion}
\label{sec:conclusion}
We presented \method, an end-to-end agent replacing fixed retrieval workflows with reinforcement learning over structured episodic memory for long-horizon dialogue QA. Hierarchical memory preserves original content across chunks, traces, and episodes. A structured action space enables adaptive, question-specific multi-turn retrieval, guided by abstention and redundancy penalties and a consolidation bonus.
LoCoMo and LongMemEval demonstrate gains over strong baselines and strategy transfer across backbone architectures and unseen datasets.

\section*{Acknowledgments}
This work was partly supported by the NSFC under No. 62402418, 62502432, the ``Pioneer and Leading Goose'' R\&D Program of Zhejiang under No. 2026C02A1233 and 2025C02034, and the Ningbo Yongjiang Talent Project under No. 2025A-119-G.

\bibliography{aaai2027}

\end{document}